\documentclass[runningheads]{llncs}

\usepackage[T1]{fontenc}
\usepackage{graphicx}
\usepackage{amsmath}
\usepackage{url}
\usepackage{booktabs}
\usepackage{array}

\newcolumntype{L}[1]{>{\raggedright\arraybackslash}p{#1}}
\begin{document}

\title{SmartInvest: Multi-View Enterprise Ranking and LLM-Assisted Investment Analysis}
\titlerunning{SmartInvest}

\author{
Jinchang~Zhang\inst{1,2} \and
Jian~Fang\inst{3} \and
Xiaojian~Sun\inst{4} \and
Gongsheng~Yuan\inst{1,2} \and
Cheng~Peng\inst{1,2} \and
Haobo~Wang\inst{1,2}\thanks{Corresponding author.} \and
Chaonan~Lu\inst{4} \and
Ziquan~Wang\inst{1,2} \and
Yibo~Wang\inst{1,2} \and
Zhenxi~Liu\inst{1,2}
}
\authorrunning{J. Zhang et al.}

\institute{
School of Software Technology, Zhejiang University \and
Innovation and Management Center, School of Software Technology (Ningbo), Zhejiang University \and
Ningbo Angel Investment Guidance Fund Co., Ltd., Ningbo, China \and
Ningbo Qifu Network Co., Ltd., Ningbo, China\\
\email{\{zhangjinchang,wanghaobo\}@zju.edu.cn}
}

\maketitle

\begin{abstract}
Identifying promising investment targets from regional enterprise databases is difficult: company features are multi-source, incomplete, and too numerous for exhaustive manual review. We present SmartInvest, a practical enterprise investment discovery and analysis system. SmartInvest builds profiles from registration, innovation, recruitment, risk, news, and financing signals, ranks companies at regional scale, and provides an Enterprise Discovery Dashboard that combines statistical overview, high-potential lead charts, and ranked enterprise lists. It also provides an enterprise investment consultation agent that rewrites analyst questions, selects database tables, generates SQL, executes queries, and synthesizes grounded answers, and supports single-company assessment and batch portfolio analysis. SmartInvest has scored more than 150,000 recent-five-year Ningbo enterprises for professional investment review. We evaluate SmartInvest on a hidden-positive ranking task: 52 high-quality Ningbo enterprises that entered formal review in the past three years are hidden inside 10,263 candidate companies, and each method is judged by how early it ranks them. Among label-free methods, SmartInvest Score (SIS) achieves the best Recall@100 and mean rank, improving Recall@100 from 21.2\% for the strongest heuristic baseline to 25.0\%. Our supervised Multi-View Enterprise Ranker (MVER), which fuses a tabular tree ranker and a language-model ranker, achieves 92.3\% Recall@100, outperforming LambdaMART by 7.7 percentage points and reducing mean hidden-positive rank from 72.4 to 59.3. These results demonstrate scalable enterprise screening, interpretable feature presentation, and LLM-assisted investment analysis in a practical discovery workflow.

\end{abstract}

\section{Introduction}

Regional investment discovery is a ranking problem before it is a reporting problem. Analysts may begin with hundreds of thousands of registered enterprises, while only a small fraction deserve immediate due-diligence attention. The available company information is scattered across heterogeneous sources: business registration, capital information, social insurance records, risk events, patents, software copyrights, recruitment activity, public news, shareholders, executives, external investments, innovation honors, and historical financing signals. Recent work on venture-capital decision making and AI-augmented VC screening shows that investment decisions are multi-factor, human-intensive, and operationally constrained by review capacity~\cite{gompers2020venture,maurer2024vc}. A practical system must therefore do more than store enterprise records. It must surface high-potential candidates, explain the ranking features, and support follow-up analysis at both the single-company and batch-portfolio levels.

SmartInvest addresses this setting as a practical system for investment-oriented enterprise assessment. The system is designed around four requirements. It must unify heterogeneous company records into a consistent enterprise profile; provide an Enterprise Discovery Dashboard that lets analysts move from regional statistics to ranked candidate inspection; expose ranking reasons through investment-relevant dimensions and features, since early-stage screening remains a human-in-the-loop decision and recent studies of financial XAI and human-centered evaluation emphasize the need to make model-assisted decisions inspectable by domain users~\cite{cerneviciene2024xai,kim2024humanxai}; and connect ranking results to grounded downstream workflows, including an enterprise investment consultation agent, single-company investment assessment, and batch analysis of candidate lists.

This paper describes SmartInvest as a multi-view assessment and validation system. The deployed assessment view is the SmartInvest Score (SIS), an interpretable scoring layer implemented in the SmartInvest web application. It produces a business-facing enterprise profile with a total score and multiple dimensions, making the assessment features inspectable. The supervised validation view is the Multi-View Enterprise Ranker (MVER). MVER-T, its tabular view, uses XGBoost over engineered enterprise features~\cite{chen2016xgboost}, a choice consistent with recent work showing that tree-based models remain strong on typical tabular data~\cite{grinsztajn2022tree,hollmann2025tabpfn}. MVER-L, its language-model view, serializes the same enterprise signals into natural-language descriptions and fine-tunes a T5 sequence classifier~\cite{raffel2020exploring} with LoRA~\cite{hu2022lora}, aligning with recent studies on LLMs for tabular prediction, generation, and understanding~\cite{fang2024llmtabular}. MVER fuses the two views at the rank level. This design separates three concerns: SIS for deployed explanation and search-space reduction, MVER for validating learnable signal in historical positives, and LLM-assisted interfaces for downstream analysis. The separation is deliberate: SIS must be stable, decomposable, and usable by downstream workflows, while supervised ranking is most valuable as a validation instrument and as a future candidate-prioritization module after calibration, temporal validation, positive-sample expansion, and human review.

The contributions are:
\begin{itemize}
\item We present a complete enterprise assessment workflow that links multi-source enterprise profiling, interpretable scoring, an Enterprise Discovery Dashboard, an enterprise investment consultation agent, single-enterprise assessment, and batch analysis.
\item We formulate MVER, a supervised multi-view enterprise ranker that combines a tabular XGBoost view (MVER-T), a language-model view (MVER-L), and rank-level fusion over the same enterprise representation.
\item We evaluate SIS, label-free baselines, supervised baselines, and MVER under the same hidden-positive protocol, clarifying the difference between explainable deployed scoring and retrieval-optimized validation.
\end{itemize}

\section{System Overview}

\begin{figure}
\centering
\includegraphics[width=\textwidth]{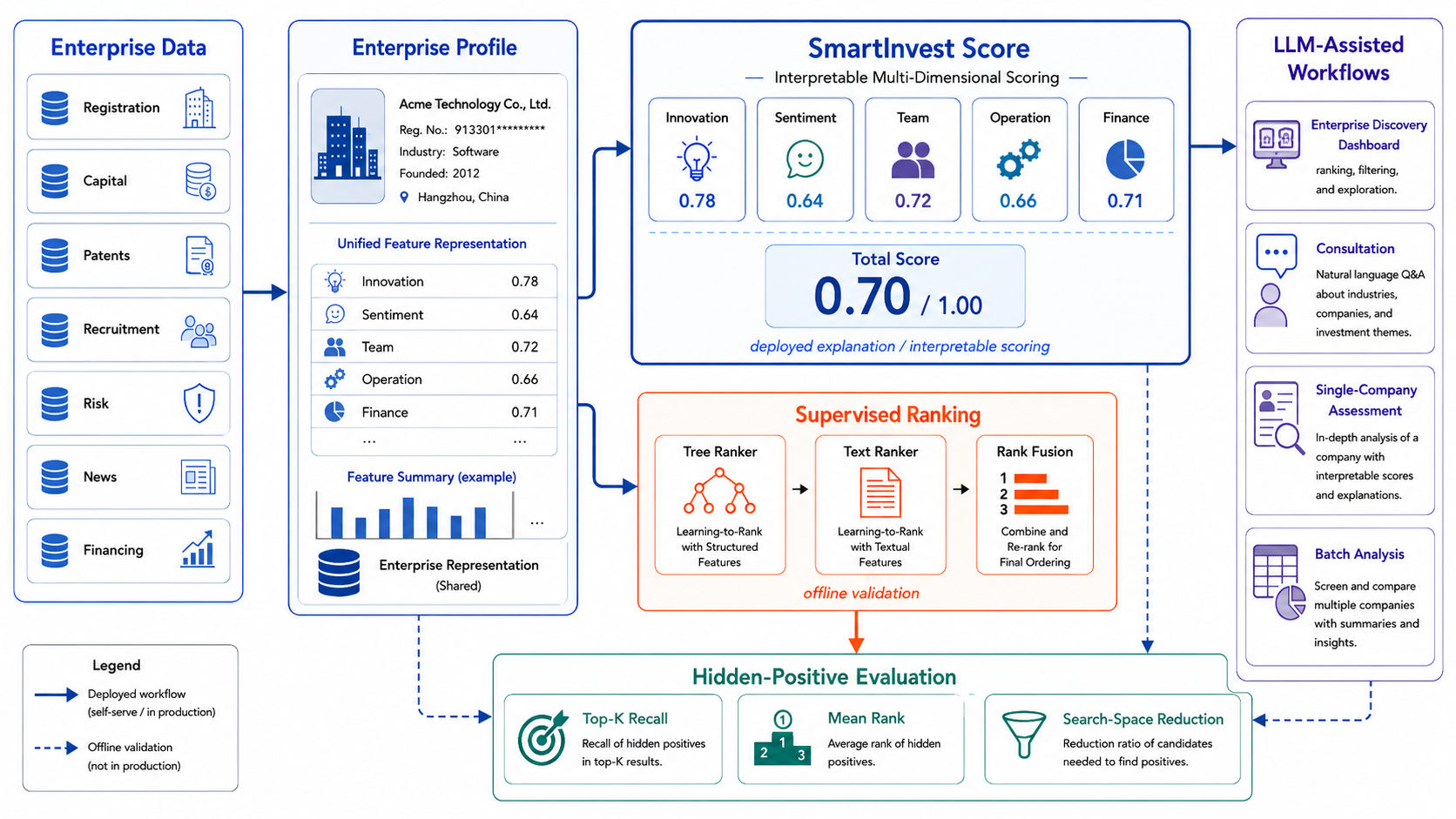}
\caption{SmartInvest system workflow. The interpretable score supports deployed explanation, while supervised validation modules test whether historical high-quality patterns are learnable from the same enterprise representation.}
\label{fig:overview}
\end{figure}

Figure~\ref{fig:overview} summarizes the SmartInvest workflow. The system ingests multi-sheet enterprise data and builds enterprise-level profiles. These profiles feed two different layers. The first is an interpretable scoring layer used by the web system for the Enterprise Discovery Dashboard, enterprise details, consultation context, and explanation. The second is an offline supervised validation layer used to test whether the enterprise representation can recover historical high-quality examples. Downstream applications consume the interpretable assessment features through discovery dashboards, single-enterprise assessment, the investment consultation agent, and batch analysis.

\subsection{Data and Artifacts}

The SmartInvest web application centers on enterprise business data stored in SQLite and consumed by Flask services. The production database contains scoring results for more than 150,000 Ningbo enterprises observed in the recent five-year window, together with core enterprise tables, score tables, risk summaries, map points, and geocoding caches. The scoring output is used as a search-space reduction layer: it narrows a large regional enterprise universe into a reviewable candidate set for subsequent professional screening.

The supervised validation module uses Excel workbooks for two pools: unlabeled enterprises and positive enterprises. In the current study, positives are high-quality Ningbo enterprises that entered the formal review stage in the past three years. They are valuable weak supervision, but they are not an exhaustive list of all high-potential companies. This distinction is important: an unlabeled enterprise may still be high-potential, so the ranking task is closer to positive-unlabeled discovery~\cite{li2024pulcpbf} than ordinary balanced binary classification. Supervised scoring therefore finds companies that resemble the selected positives; it validates feature effectiveness and reveals future learning potential, but it should not be treated as a complete investment-quality oracle while the positive set remains small.

\subsection{Application Workflows}

\begin{figure}[t]
\centering
\includegraphics[width=\textwidth]{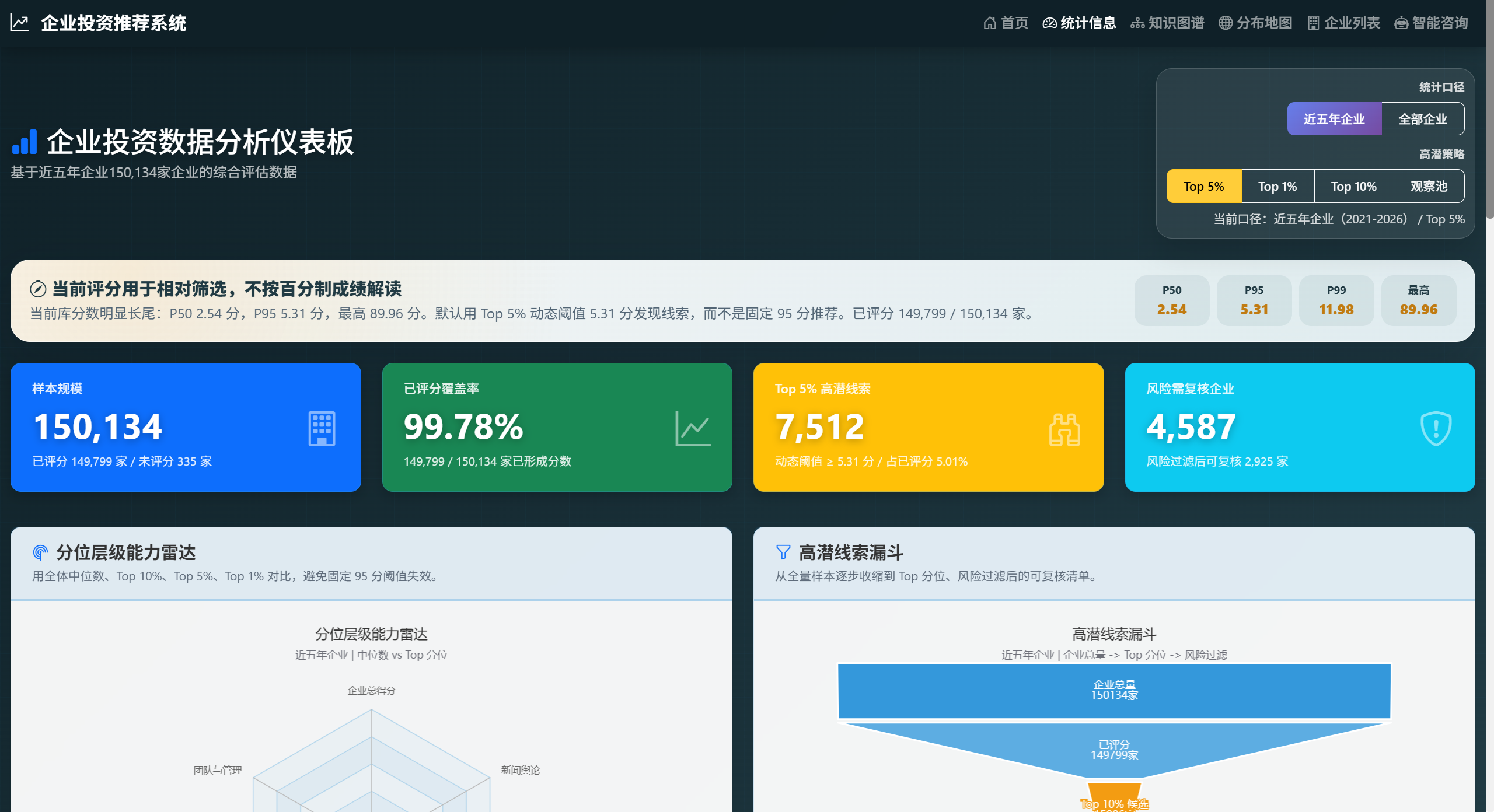}
\caption{Statistical overview in the Enterprise Discovery Dashboard. Analysts inspect regional scale, scoring coverage, high-potential leads, risk-review companies, score distributions, recommendation funnels, and opportunity charts before entering company-level review.}
\label{fig:dashboard-statistics}
\end{figure}

\begin{figure}[t]
\centering
\includegraphics[width=\textwidth]{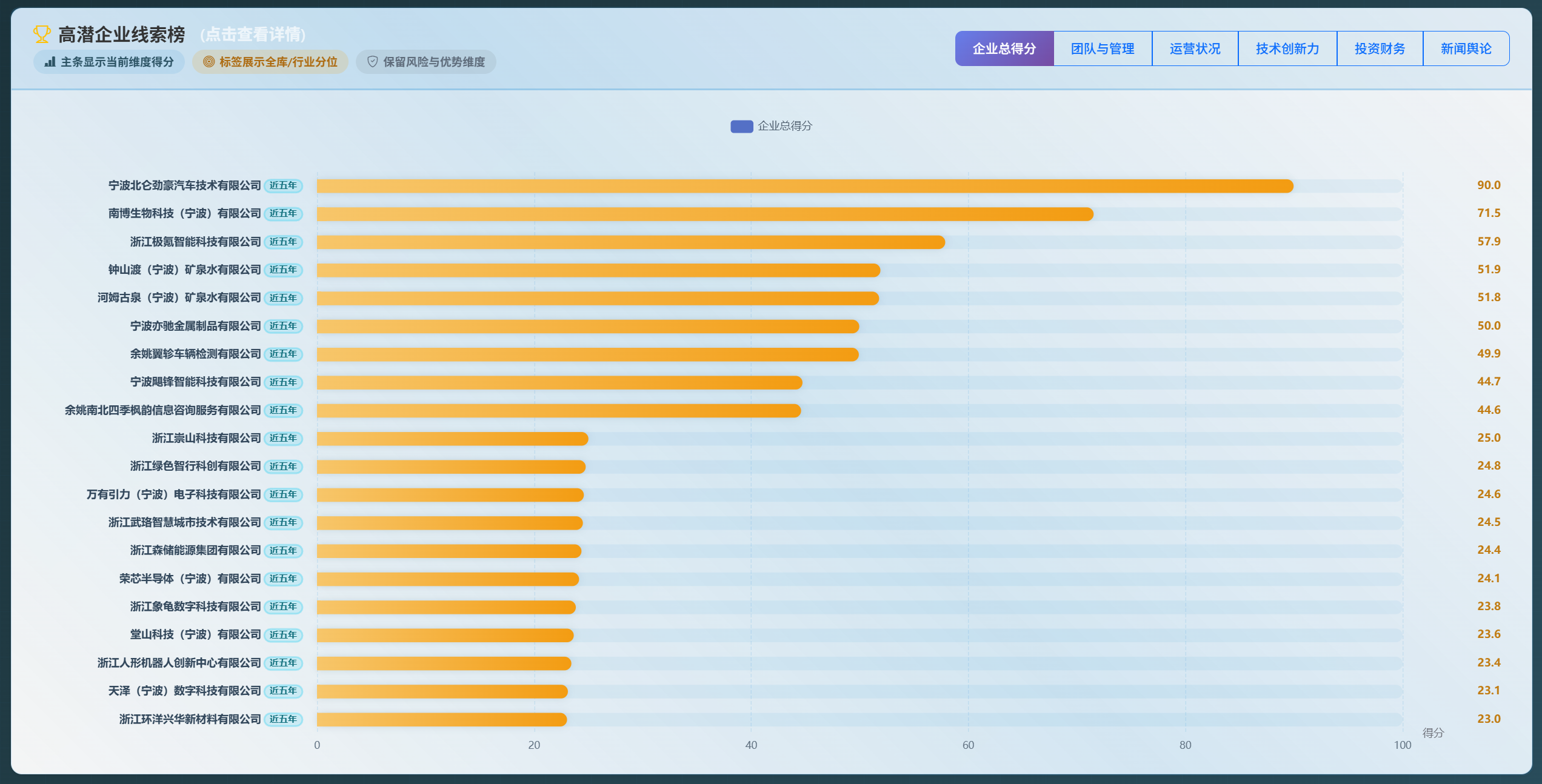}
\caption{Ranked enterprise list in the Enterprise Discovery Dashboard. Analysts search and filter companies, switch analysis scopes, apply score thresholds, and navigate candidate enterprises by rank percentile.}
\label{fig:dashboard-list}
\end{figure}

The user-facing system supports four analysis workflows. The first is the Enterprise Discovery Dashboard, which merges the statistical information page and the enterprise-list page into one screening workflow. Analysts start from aggregate cards for sample scale, scoring coverage, high-potential leads, and risk-review companies, then inspect charts for percentile-level capability profiles, recommendation funnels, score distributions, Top-5\% dimension lift, high-potential enterprise leaderboards, and industry opportunity matrices. They can then drill down to the ranked enterprise list, search company names, switch between recent-five-year and full-enterprise scopes, filter by industry, business status, ICP filing, recruitment activity, software copyright, news signal, and score threshold, and navigate by pagination or rank percentile. Figures~\ref{fig:dashboard-statistics} and~\ref{fig:dashboard-list} illustrate these two dashboard views. In the explanation workflow, analysts inspect multi-dimensional scores and profile features for a selected company. In the consultation workflow, the investment consultation agent rewrites analyst questions, selects relevant database tables, generates SQL, executes the query, and synthesizes grounded answers from local company records. In the batch workflow, analysts upload a list of companies and compare the group against full-database or funded-enterprise benchmarks. These workflows motivate the method design in the next section.

\section{Multi-View Enterprise Assessment and Validation}

SmartInvest uses one deployed assessment component and one supervised multi-view ranking component. They are not competing descriptions of the same business score. Instead, they answer different questions. SIS asks how analysts should reason about an enterprise in a transparent and auditable way. MVER asks whether historical positives can be retrieved from the unlabeled population by learning from the same enterprise profile. Its tabular view, MVER-T, captures structured feature interactions; its language-model view, MVER-L, captures patterns expressed in serialized company descriptions; and the fused MVER score measures whether the two views provide complementary ranking signals.

This separation is central to the system design. Historical positives are useful but incomplete: many promising enterprises may not yet have received observable funding, and observed funding or review outcomes reflect geography, industry cycles, investor access, and data availability. A supervised probability trained on such labels is therefore a strong retrieval signal, but not automatically a deployable investment assessment. SmartInvest uses MVER to answer ``does the representation contain predictive signal?'' and ``which signals could improve future candidate discovery?'' It uses SIS to answer ``which interpretable features can we show to analysts now, and how can downstream workflows consistently consume them?''

Formally, the two layers estimate different quantities. The supervised score is a label-conditional similarity to the observed positive set,
\[
s_{\mathrm{sup}}(e)=P_{\theta}\!\left(e\in\mathcal{P}\mid \phi(e)\right),
\]
where \(\mathcal{P}\) denotes enterprises that entered formal review and \(\phi(e)\) is a structured or textual profile. SIS instead evaluates enterprise quality through a decomposable multi-criteria utility \(S_{\mathrm{SIS}}(e)\), which can be inspected and reused by downstream applications.

All assessment views are built from the same enterprise-level profile rather than from separate data sources. SIS aggregates normalized feature signals into interpretable business dimensions; MVER-T consumes the same profile as a structured numerical vector; and MVER-L serializes the same nonzero feature signals into a natural-language company description. Table~\ref{tab:features} summarizes the shared feature groups. This design lets MVER validate whether the feature representation used by SIS contains learnable investment signal.

\begin{table}
\caption{Shared enterprise feature groups used by SIS, MVER-T, and MVER-L.}
\label{tab:features}
\centering
\small
\setlength{\tabcolsep}{4pt}
\begin{tabular}{@{}L{0.25\textwidth}L{0.63\textwidth}@{}}
\toprule
Feature group & Representative signals\\
\midrule
Business scale & registered capital, paid-in capital, paid ratio, insured employees, age\\
Partnership network & number of partners, partner legal-person/shareholder/executive counts\\
Risk & total risks, high risks, warning risks, self/related/change risks, high-risk ratio\\
Recruitment & position count, maximum salary, education level, city coverage, recent jobs\\
Intellectual property & patents, invention grants, invention publications, recent patents, software copyrights\\
Investment and finance & external investments, active investee rate, total investee capital, financing-round score\\
Innovation honor & little-giant flag, high-tech enterprise flag, innovation score\\
Public signal & total news count, recent news count\\
\bottomrule
\end{tabular}
\end{table}

\subsection{Interpretable Enterprise Scoring}

The SmartInvest web application maintains SIS, an interpretable enterprise score with a total score and five investment-relevant dimensions: technological innovation, public sentiment, team and management, operations and talent attraction, and investment/financial status. The design follows the spirit of multi-criteria decision analysis, where alternatives are evaluated by multiple objectives rather than by a single latent label~\cite{belahcene2024guided,hwang1981multiple}. Feature weights are estimated with an entropy-style dispersion scheme, and the resulting dimensions are exposed to users rather than hidden behind a black-box probability. SIS is used in dashboards, enterprise lists, enterprise detail pages, and the consultation agent. It also supports risk-aware explanation: risk counts and high-risk counts are presented as structured risk features rather than compressed into a single opaque penalty.

Let \(z_{ef}\in[0,1]\) be the direction-aware normalized value of feature \(f\) for enterprise \(e\), with larger values indicating stronger investment signals. For \(n\) enterprises, dispersion weighting is computed as
\[
p_{ef}=\frac{z_{ef}}{\sum_{e'=1}^{n}z_{e'f}+\varepsilon}, \quad
H_f=-\frac{1}{\log n}\sum_{e=1}^{n} p_{ef}\log(p_{ef}+\varepsilon), \quad
w_f=\frac{1-H_f}{\sum_{j}(1-H_j)} .
\]
For a business dimension \(g\) with feature set \(\mathcal{F}_g\), the dimension score and SIS are
\[
S_g(e)=\sum_{f\in\mathcal{F}_g}w_f z_{ef}, \qquad
S_{\mathrm{SIS}}(e)=\sum_g \lambda_g S_g(e),
\]
where \(\lambda_g\) is the business weight of dimension \(g\). This formulation makes the score both computable at scale and auditable at the level of dimensions and individual feature signals.

This layer answers the analyst-facing question ``why does this company deserve attention?'' A company may be highlighted because it has strong technological innovation, positive public sentiment, active recruitment, meaningful investment activity, or comparatively low risk. Since these dimensions are inspectable, the score is suitable for dashboards, LLM prompts, and due-diligence discussion. In deployment, SIS has shown strong generalization because it does not depend on a small positive set: the same scoring contract can be applied to newly registered companies, under-labeled sectors, and enterprises outside the current positive-sample distribution. The generated high-score lists have been manually reviewed on a professional investment-service platform and were found to surface many valuable investment candidates. In the experiments, we evaluate SIS under the same hidden-positive setting as the supervised rankers, but we do not expect it to optimize the same objective: it is designed for search-space reduction, explanation, and auditability rather than label-driven retrieval alone.

SIS is also the contract between ranking and downstream analysis. The enterprise list uses it for sorting, filtering, percentile-style badges, and review-set construction. The single-enterprise assessment workflow reads the total score, dimension scores, rank percentile, and supporting features to generate a recommendation with explicit reasons. The batch-analysis workflow aggregates the same dimensions over an uploaded company list and compares the portfolio with background or funded-enterprise benchmarks. The consultation agent can retrieve these scores and their underlying database records through SQL and present them in natural language. Because all downstream modules consume the same decomposable score, analysts see a consistent explanation regardless of whether they start from search, a company detail page, a batch upload, or a conversational query.

We therefore do not replace SIS with a supervised probability in the current system. A supervised score is harder to decompose into stable business dimensions, can change when labels or class balance change, and may learn the selection mechanism of the current positive set rather than intrinsic enterprise quality. MVER is valuable for offline validation and future prioritization, and its strong hidden-positive performance suggests substantial deployment potential. However, deployment requires more positive samples, calibration, temporal holdout validation, bias checks, and an explanation interface acceptable to analysts.

\subsection{MVER-T: Tabular Enterprise Ranker}

MVER-T transforms the shared enterprise profile into a wide feature table and trains an XGBoost classifier~\cite{chen2016xgboost}. The feature extraction process is enterprise-centric: records from multiple sheets are grouped by company name and aggregated into the numerical signals summarized in Table~\ref{tab:features}. We use classification scores as ranking scores because the operational goal is to surface the most promising enterprises for review, aligning with learning-to-rank formulations for retrieval~\cite{li2024ltrgr}.

The purpose of MVER-T is not to replace SIS in downstream workflows. It is an offline validation model: if it can recover hidden positives, then the enterprise representation used by SmartInvest contains investment-relevant signal beyond manual search. Its errors also identify where SIS may be conservative and where future versions could add calibrated learning-based prioritization.

Let \(x_e\) be the structured feature vector of enterprise \(e\). The model estimates
\[
s_{\mathrm{T}}(e)=P_{\theta_T}(y_e=1\mid x_e),
\]
where \(y_e=1\) means that the enterprise resembles known positive examples. XGBoost is suitable for heterogeneous tabular features and imbalanced enterprise data because it combines boosted decision trees, regularized objectives, column subsampling, and instance weighting. In our implementation, class imbalance is handled through a positive-class weight.

\subsection{MVER-L: Language-Model Enterprise Ranker}

MVER-L uses the same enterprise feature table but changes the representation. Instead of passing numerical columns directly to a tree model, it serializes nonzero enterprise features into a Chinese textual profile. For example, a row may become a sequence containing phrases such as registered capital, insured employees, invention-patent grants, recent recruitment activity, innovation honors, and risk counts. A T5 sequence classification model is then fine-tuned to distinguish known positive enterprises from unlabeled ones.

The textual representation is useful for two reasons. First, it provides a second inductive bias: the model can attend over a compact natural-language description of the enterprise rather than over independent numeric columns. Second, it creates a representation that is closer to the way analysts describe companies, which aligns with downstream LLM-assisted explanation. The implementation fine-tunes T5-base with LoRA adapters, using the positive label as the classification target:
\[
s_{\mathrm{L}}(e)=P_{\theta_L}(y_e=1\mid \mathrm{text}(e)).
\]

\subsection{MVER: Multi-View Enterprise Ranker}

MVER-T and MVER-L produce scores with different distributions, so directly averaging raw probabilities is poorly calibrated. We therefore use rank-level fusion, following recent rank-aggregation studies showing that consensus rankings can combine complementary signals~\cite{wang2024rankaggregation}. For every enterprise appearing in both ranking files, the raw scores are converted to percentile ranks:
\[
r_{\mathrm{T}}(e)=\mathrm{pctRank}(s_{\mathrm{T}}(e)), \quad
r_{\mathrm{L}}(e)=\mathrm{pctRank}(s_{\mathrm{L}}(e)).
\]
The fused score is
\[
s_{\mathrm{MVER}}(e)=\alpha r_{\mathrm{T}}(e)+(1-\alpha)r_{\mathrm{L}}(e).
\]
This late-fusion design is simple but effective: it preserves the ordering signal of each view while avoiding score-scale mismatch. In the experiments, the final MVER row reports the selected fused model, while diagnostic weight analysis is discussed separately.

\section{LLM-Assisted Investment Analysis}

Scoring alone does not complete the analyst workflow. After the system presents an enterprise assessment, users need to understand the supporting features, ask follow-up questions, and compare batches of companies. SmartInvest uses LLMs as an analysis and explanation layer, not as the primary ranking or assessment model. The LLM layer consumes SIS and its supporting database records; it does not overwrite the score with free-form model judgment. This follows recent work on retrieval-augmented generation and LLM-based text-to-SQL, where language models are grounded by external data, schema selection, and database execution rather than by parametric knowledge alone~\cite{huang2026rag,pourreza2023dinsql,zhu2024textsqlsurvey,talaei2024chess}.

\subsection{Intelligent Consultation}

The consultation agent follows a database-grounded pipeline:
\[
\mathrm{rewrite}\rightarrow \mathrm{choose\ tables}\rightarrow \mathrm{generate\ SQL}\rightarrow \mathrm{execute\ SQL}\rightarrow \mathrm{answer}.
\]
Given a user query, the agent first contextualizes it with recent dialogue history and grounds the request against the database schema by selecting the most relevant tables. It then synthesizes a SQLite query, executes it over the local enterprise database, and uses the returned rows as the factual context for answer generation. The final response is produced in Chinese and is explicitly tied to the retrieved company records rather than to the model's parametric knowledge alone.

The agent includes safeguards important for deployment. It limits prompt size, selects important columns, truncates large result sets, and falls back to core enterprise-table lookup when generated SQL fails for single-company analysis. It also collects layered company facts such as risk details, public news, legal-person news, competitors, innovation honors, business descriptions, and investment events. The answer prompt explicitly requires distinguishing local database facts from model-internal reasoning.

\begin{figure}[t]
\centering
\includegraphics[width=\textwidth]{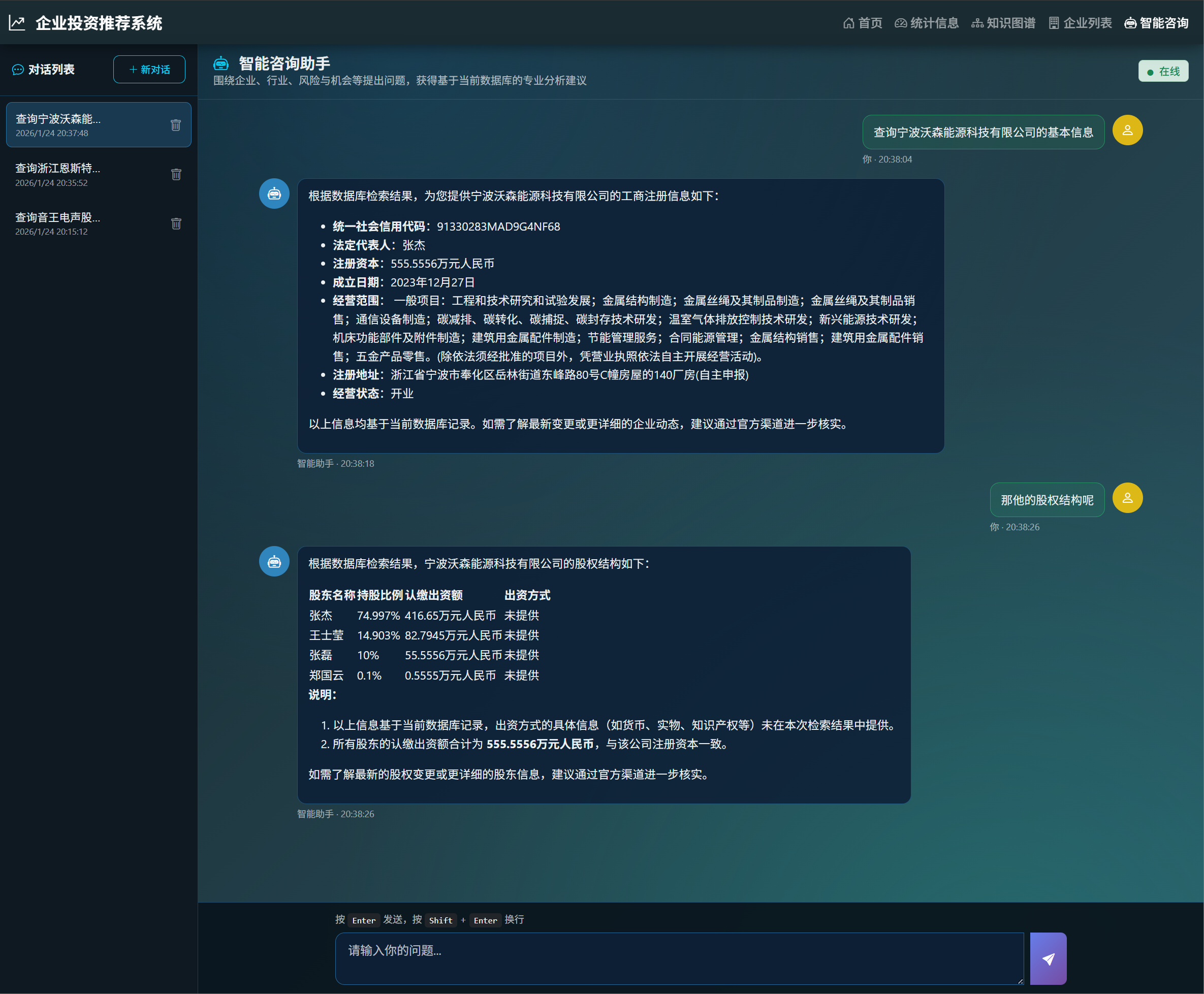}
\caption{Investment consultation agent. SmartInvest rewrites analyst questions, selects relevant database tables, executes SQL queries, and synthesizes grounded answers from local enterprise records.}
\label{fig:consult-agent}
\end{figure}

The scoring layer gives the consultation agent a stable analytical anchor. When a user asks why a company is recommended, which risks deserve attention, or how two companies differ, the agent can retrieve the total score, dimension scores, and raw database records behind those dimensions. This design avoids asking the LLM to invent an investment score from its parametric knowledge; the model's role is to translate database-grounded features into an analyst-readable answer. Figure~\ref{fig:consult-agent} shows the consultation interface.

\subsection{Single-Enterprise Assessment}

The single-enterprise assessment workflow receives a company name, retrieves or supplements company data, computes interpretable scores and rank percentiles, and generates an investment recommendation. SIS provides the structured features consumed by this workflow; supervised probabilities are not exposed as downstream business scores.

This design is intentionally conservative. The LLM is not asked to decide the assessment by itself. It explains the rule-based score and supporting features, which reduces the risk that unsupported model knowledge dominates the recommendation.

\subsection{Batch Enterprise Analysis}

\begin{figure}[t]
\centering
\includegraphics[width=\textwidth]{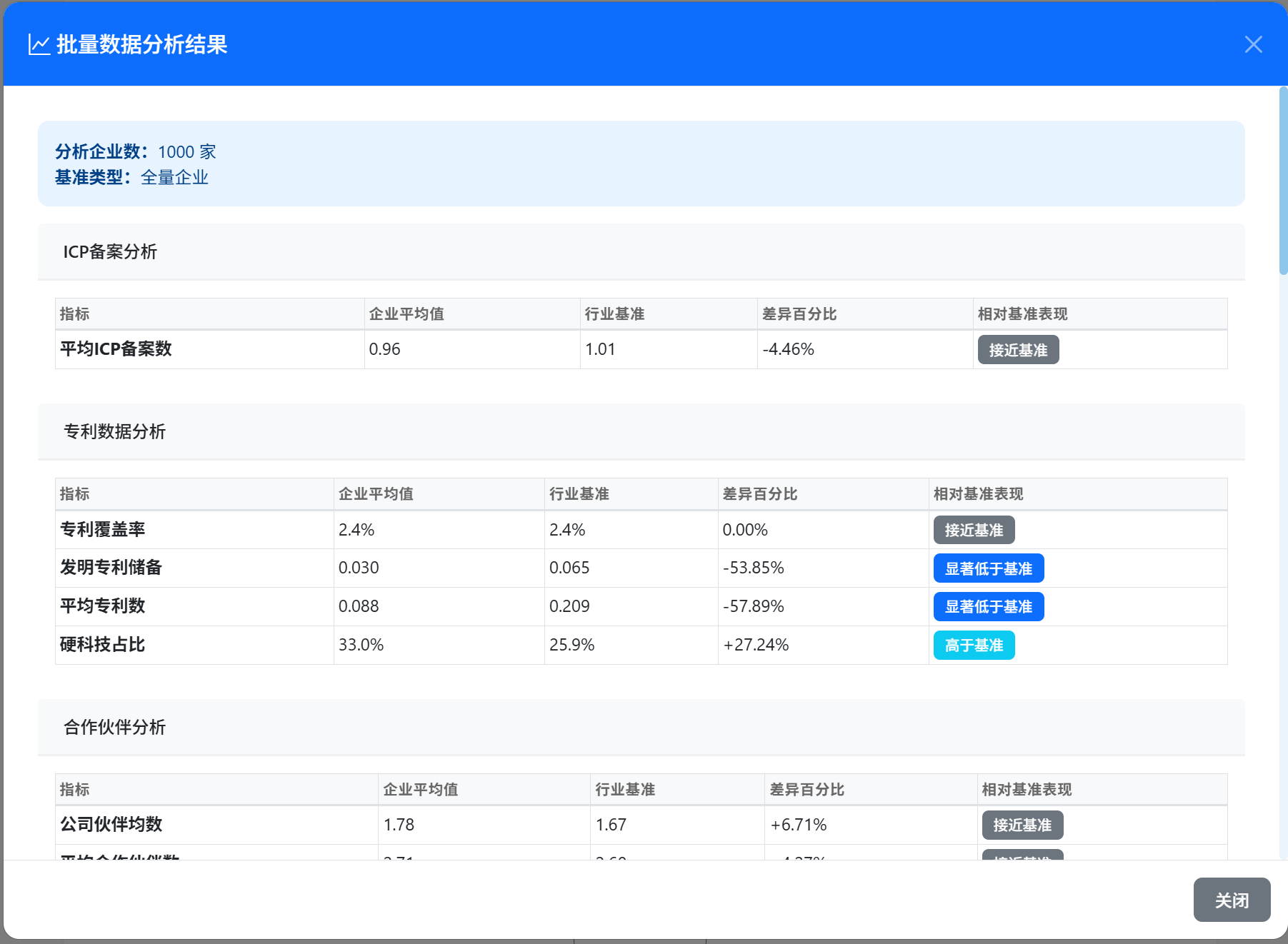}
\caption{Batch enterprise analysis. Analysts upload candidate company lists and compare their aggregate SIS dimensions and feature statistics against reference populations.}
\label{fig:batch-analysis}
\end{figure}

Investment teams often evaluate a list of companies rather than a single company. The batch analysis module accepts text or Excel files, detects company-name columns, checks database coverage, and computes aggregate metrics for in-database companies. It compares the uploaded portfolio with benchmarks such as all enterprises or historically funded enterprises and reports relative differences. This workflow allows analysts to ask whether a project pool is broadly stronger than the background population, and in which dimensions. The same SIS dimensions make the comparison interpretable: a portfolio may underperform on public sentiment but outperform on innovation or recruitment, which is more actionable than a single black-box probability. Figure~\ref{fig:batch-analysis} shows the resulting portfolio comparison interface.

\section{Experiments and Demo Evaluation}

We evaluate SmartInvest with a hidden-positive ranking protocol and an end-to-end workflow analysis. The central question is not whether SIS should be replaced by a supervised model. Instead, we ask two questions: how much historical-positive signal is captured by label-free scoring, and how much additional signal can be learned by offline supervised rankers under the same setting. This framing matches the system architecture: SIS must support explanation and downstream action, while MVER measures the headroom available from label-driven retrieval.

\subsection{Hidden-Positive Protocol}

The positive set consists of high-quality Ningbo enterprises that entered the formal review stage in the past three years. To make the evaluation easy to interpret, we hide 52 of these positive enterprises inside a candidate pool of 10,263 companies and ask each method to rank the full pool. Supervised rankers are trained without seeing the labels of the hidden positives. SIS and other label-free baselines are evaluated on the same mixed pool without using any labels for training. After scoring the pool, we reveal the 52 hidden positives and measure whether they were ranked near the top. This protocol directly simulates the discovery scenario: useful methods should move future high-quality companies from a large search space into a small review list.

We report Recall@100, Recall@200, Recall@500, and mean rank. Recall@K is the percentage of hidden positives ranked in the top \(K\). Mean rank measures the average position of hidden positives and is lower when the model surfaces positives earlier. For SIS, we additionally report lift over random ordering because it is a label-free assessment policy rather than a retrieval-trained classifier.

\subsection{Ranking Results}

Table~\ref{tab:rule-results} first evaluates SIS as a zero-label candidate generator. We reconstruct the mixed pool from raw multi-sheet enterprise records and run the SmartInvest feature-extraction, mode-imputation, entropy-weighting, and weighted-scoring pipeline directly; the raw records cover all 10,263 enterprises and all 52 hidden positives. We compare SIS with random ordering, single-aspect heuristics, TOPSIS-style multi-criteria ranking~\cite{hwang1981multiple}, a VC-style expert rubric derived from common venture-screening factors~\cite{gompers2020venture}, and direct LLM scoring using Qwen3-4B~\cite{yang2025qwen3}. SIS achieves the strongest Recall@100 among label-free methods and places 61.5\% of hidden positives in the top decile. Its Recall@100 is 25.6x higher than random ordering. This result is useful for deployment: without using any investment labels, SIS reduces the analyst's review space by about one order of magnitude while preserving a majority of hidden positives in the top decile.

\begin{table}
\caption{Label-free candidate generation under the hidden-positive protocol. Recall values are percentages over 52 hidden positives.}
\label{tab:rule-results}
\centering
\small
\setlength{\tabcolsep}{4pt}
\begin{tabular}{@{}lrrrr@{}}
\toprule
Method & R@100 & R@200 & R@500 & Mean rank\\
\midrule
Random ordering & 1.0 & 1.9 & 4.9 & 5132.0\\
Scale heuristic & 0.0 & 5.8 & 23.1 & 3474.9\\
Innovation heuristic & 13.5 & \textbf{34.6} & 50.0 & 2827.0\\
Talent heuristic & 5.8 & 19.2 & 26.9 & 4571.1\\
Risk-adjusted heuristic & 21.2 & 28.8 & 44.2 & 1826.3\\
TOPSIS & 5.8 & 15.4 & 48.1 & 1194.7\\
Entropy-TOPSIS & 5.8 & 19.2 & 48.1 & 1281.0\\
VC rubric & 17.3 & 23.1 & 44.2 & 1260.8\\
Direct LLM scoring & 3.8 & 5.8 & 11.5 & 5456.2\\
\textbf{SIS} & \textbf{25.0} & \textbf{34.6} & \textbf{50.0} & \textbf{1106.5}\\
\bottomrule
\end{tabular}
\end{table}

The label-free results highlight the operating point needed in practice. TOPSIS-style baselines can recover positives in broader candidate regions, but their early precision is weak. SIS gives the best Recall@100 and the best mean rank among label-free methods, which is more aligned with a professional review workflow where analysts inspect a short list first. Direct LLM scoring performs poorly without database grounding, supporting our choice to use LLMs for consultation and explanation rather than as a stand-alone scoring oracle.

Table~\ref{tab:ranking-results} reports supervised ranking under the same hidden-positive setting. We include standard supervised baselines, PU-GBDT, LambdaMART~\cite{burges2010ranknet,ke2017lightgbm}, and the proposed MVER family. MVER-T is the tabular XGBoost view, MVER-L is the language-model view, and MVER is their rank-level fusion. The XGBoost and T5 views have a rank correlation of 0.375, indicating meaningful but not redundant complementarity.

\begin{table}
\caption{Supervised ranking results under the hidden-positive protocol. Recall values are percentages over 52 hidden positives.}
\label{tab:ranking-results}
\centering
\small
\setlength{\tabcolsep}{5pt}
\begin{tabular}{@{}lrrrr@{}}
\toprule
Method & R@100 & R@200 & R@500 & Mean rank\\
\midrule
Logistic regression~\cite{cox1958regression} & 57.7 & 73.1 & 86.5 & 357.5\\
Linear SVM~\cite{cortes1995support} & 59.6 & 75.0 & 88.5 & 352.6\\
Random forest~\cite{breiman2001random} & 71.2 & 86.5 & 96.2 & 138.0\\
PU-GBDT & 82.7 & 92.3 & 96.2 & 97.5\\
LambdaMART & 84.6 & 92.3 & 96.2 & 72.4\\
MVER-T & 86.5 & 94.2 & 98.1 & 88.6\\
MVER-L & 86.5 & 88.5 & 92.3 & 169.9\\
\textbf{MVER} & \textbf{92.3} & \textbf{96.2} & \textbf{98.1} & \textbf{59.3}\\
\bottomrule
\end{tabular}
\end{table}

The supervised rankers retrieve more hidden positives in the top ranks because they are trained explicitly to imitate the current positive set. This does not contradict the deployed role of SIS. SIS is a deployable, interpretable prior that provides strong enrichment over random ordering and supports explanation, while supervised ranking quantifies how much additional retrieval performance can be obtained when historical labels are available. MVER-T is the strongest single view overall, while MVER-L matches its top-100 recall and finds a different set of early positives because the serialized profile exposes feature combinations in a language-like form. Their fusion improves Recall@100 from 86.5\% to 92.3\% and reduces mean rank from 88.6 to 59.3. These results support our design choice: SmartInvest uses SIS for downstream explanation, while MVER serves as an offline validation instrument and a possible future ranking extension.

In operational terms, MVER is meaningful because it audits the representation and estimates the value of learning from historical investment outcomes. It can guide feature development, reveal which signals are most predictive, and provide an offline upper bound for candidate retrieval. However, because it is label-dependent and less directly decomposable, it is not the default substrate for consultation, single-company recommendation, or batch comparison in the current system.

\section{Conclusion}

SmartInvest is a practical system for enterprise investment assessment. It combines SIS, MVER, and LLM-assisted workflows. The key design choice is to separate deployed assessment from offline validation: SIS supports transparent downstream reasoning, while MVER tests how much historical-positive signal is learnable from the same enterprise representation. Hidden-positive evaluation shows that SIS is a strong label-free candidate generator, and that MVER can further improve retrieval when historical labels are available. The current system therefore uses SIS as the shared substrate for explanation, consultation, single-company assessment, and batch analysis, while treating MVER as a validation tool and a candidate for future calibrated prioritization. Future work includes time-split validation with future funding events, stronger calibration of ranking scores, positive-sample expansion, and human-subject evaluation with investment analysts.

\begin{credits}
\subsubsection{\ackname} This paper is supported by Ningbo Key Research and Development Program (No. 2025Z190). Haobo Wang is also supported by the Ningbo Yongjiang Talent Introduction Programme (No. 2023A-399-G).

\subsubsection{\discintname} The authors have no competing interests to declare that are relevant to the content of this article.

\end{credits}

\end{document}